\pdfoutput=1
\documentclass[10pt,twocolumn,letterpaper]{article}

\usepackage[pagenumbers]{cvpr}
\usepackage{graphicx}
\usepackage{xspace}
\newcommand{\method}{\textbf{\textsc{Varve}}\xspace}

\usepackage{booktabs}
\usepackage{array}
\usepackage{xspace}

\usepackage{iftex}

\definecolor{cvprblue}{rgb}{0.21,0.49,0.74}
\usepackage[pagebackref,breaklinks,colorlinks,allcolors=cvprblue]{hyperref}

\def\confName{CVPR}
\def\confYear{2027}

\title{Keep the Recent, Tier the Past:\\Bounded KV Memory for Streaming Video with Hybrid VLMs}

\author{
Xiaohan Wang\textsuperscript{1,*} \quad
Ziyu Xu\textsuperscript{2,*} \quad
Chenlong Wang\textsuperscript{3} \quad
Xuyi Yang\textsuperscript{4} \quad
Anning Hu\textsuperscript{5} \\
Xiaoxing Wang\textsuperscript{5} \quad
Zheng Ji\textsuperscript{1,\dag} \\[0.5em]
\normalsize
\textsuperscript{1}Wuhan University \quad
\textsuperscript{2}Carnegie Mellon University \\[0.3em]
\small
\textsuperscript{3}Johns Hopkins University \\[0.3em]
\small
\textsuperscript{4}HKUST \quad
\textsuperscript{5}Shanghai Jiao Tong University\\[0.3em]
\small
\textsuperscript{*}Equal contribution. \qquad
\textsuperscript{\dag}Corresponding author.
}

\begin{document}
\maketitle
\begin{abstract}

A video stream can continue indefinitely, yet memory is always limited.
The key challenge for a video assistant lies in determining what to retain and what to discard.
We first examine the hybrid architecture of the Qwen3.5 series, which combines Gated DeltaNet layers with full-attention layers.
Our study shows that retaining even randomly selected older key-value (KV) entries in full-KV attention layers improve question answering, despite the recurrent state having processed the entire stream.
However, existing token importance scores exhibit distinct retention bias, allowing scoring preferences to directly shape which periods remain represented when historical entries compete in a single pool.
We therefore introduce \method, a training-free, query-independent KV-retention policy that allocates historical memory across age ranges before selecting tokens by importance.
At matched memory on Qwen3.5-9B, \method ranks first or second across seven benchmarks against 6 KV-compression baselines, achieving 67.1\% on Video-MME and 69.9\% M-Avg on MLVU.
Memory sweeps show that it retains 90\% of full-KV accuracy at \(18.3\times\) compression on DelayRecall and \(8.2\times\) on a CG-Bench development subset.
This work highlights explicit temporal coverage as a design consideration, paving the way for future bounded-memory streaming systems.
\end{abstract}

\vspace{-1em}
\section{Introduction}
\label{sec:intro}

\begin{figure}[t]
  \centering
  \includegraphics[width=\linewidth]{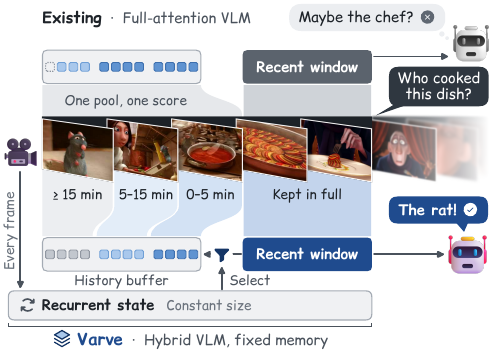}
  \caption{\textbf{\method keeps every period of a stream within a fixed memory.}
  A question arrives at the current frame, but its evidence lies far in the past; faded frames have not arrived yet.}
  \label{fig:teaser}
  \vspace{-1em}
\end{figure}

A video stream can continue indefinitely, yet a streaming video assistant must operate within a fixed memory budget at all times.
An ideal streaming video assistant must decide what to keep and what to discard while preserving evidence for questions about both ongoing events and the distant past.
Keeping the full Key-Value (KV) cache makes memory grow with stream length, whereas retaining only recent context removes direct access to earlier evidence.
These retention decision must be made before the assistant knows when a question will arrive or which part of the stream it will concern.
The challenge is therefore to preserve useful evidence across time under bounded memory and without knowledge of future questions.

To investigate this problem, we conduct a preliminary study using the frozen Qwen3.5-9B~\cite{qwen3.5}, a hybrid vision--language model (VLM).
Its architecture combines Gated DeltaNet (GDN) layers~\cite{yang2025gated}, which compress past inputs into fixed-size recurrent states, with a smaller number of full-attention layers that maintain token-level KV.
Since only the full-attention layers require a growing KV cache, this backbone accommodates approximately three times as many KV tokens as Qwen3-VL-8B~\cite{bai2025qwen3} under our matched persistent-memory budget.
Even when recurrent states have processed the entire stream, reallocating part of the recent window to randomly selected historical KV entries improves question-answering accuracy.

Retaining explicit history leaves a further challenge: deciding which older entries should occupy the limited buffer.
Existing importance scores exhibit distinct preferences.
Accumulated attention~\cite{zhang2023h2o} favors early exposure, while exposure normalization~\cite{ren2024efficacy} reduces this advantage.
Recurrent-state write magnitude~\cite{cui2026hippocampus} favors tokens that produce large state updates, including those associated with abrupt scene changes.
When all historical candidates compete in a single ranked pool (\cref{fig:teaser}), these preferences influence not only which tokens survive but also which periods remain represented.
Since future questions may concern different parts of the past, we treat temporal coverage as an explicit budgeting decision, separating how much memory each historical age range receives from which tokens are selected within it.

Following this principle, we propose \method, a training-free, query-independent KV-retention policy for hybrid VLMs.
The name draws on varves, annual sediment layers that preserve a chronological record of a lake's history.
As shown in \cref{fig:teaser}, \method preserves the recent window in full and partitions out-of-window candidates into three age tiers according to time since window exit.
It allocates the fixed history budget equally across tiers, redistributing unused quota when a tier has insufficient candidates.
Within each tier, it first fills half of the quota using exposure-normalized attention~\cite{ren2024efficacy}, then fills the remaining slots using per-token recurrent-state write magnitude~\cite{cui2026hippocampus}.

We compare \method with five KV-compression baselines and one concurrent work on Qwen3.5-9B at matched persistent-memory budgets across seven benchmarks (\cref{tab:samebackbone}).
Among these methods, \method ranks first or second across all seven benchmarks, improving over the strongest baseline by 2.0, 3.0, and 4.5 points on DelayRecall, CG-Bench, and LVBench, respectively.
It also achieves 67.1\% accuracy on Video-MME and 69.9\% M-Avg on MLVU, extending the evaluation to offline video question answering.
Memory sweeps further show that \method retains 90\% of full-KV accuracy at \(18.3\times\) compression on our DelayRecall diagnostic and \(8.2\times\) on a CG-Bench development subset.

In summary, our contributions are:
\begin{itemize}
  \item We show that the recurrent state of a hybrid VLM does not replace the tokens that leave the recent window, and that a small KV history buffer beyond the window recovers much of the lost recall.
  \item We propose \method, a training-free, query-independent retention policy that selects this history with two complementary signals, attention from the attention layers and write magnitude from the recurrent layers.
  \item \method further divides this history buffer across three tiers of token age, each with its own share of the budget, making its coverage of the past explicit rather than a by-product of the scores.
\end{itemize}

\section{Preliminary Analysis}
\label{sec:preliminary}
 In this part, we examine three questions that motivate our memory design:
\textbf{(a)} which backbone uses a fixed memory budget efficiently,
\textbf{(b)} whether explicit historical KV remains useful alongside recurrent state,
and \textbf{(c)} how existing importance scores affect historical retention.
\vspace{-1em}

\paragraph{Experimental setup.}
We use frozen backbones and report question-answering accuracy on CG-Bench~\cite{chen2025cg}, LVBench~\cite{wang2025lvbench}, and our diagnostic evaluation, \textit{DelayRecall}.
We construct DelayRecall by inserting real clips with associated human-annotated questions into hour-long video streams at 5, 20, and 35 minutes, and asking the questions after prescribed delays.
This setting allows us to examine both answer accuracy and the survival of cue tokens associated with the inserted clips.
Full construction and evaluation protocols are detailed provided in the experimental section.
Unless otherwise stated, persistent memory is limited to 146\,MiB, including KV and recurrent / convolution states but excluding model weights.

\begin{table}[t]
    \caption{
    \textbf{Backbone memory efficiency.} 
    We compare hybrid Qwen3.5-9B with full-attention Qwen3-VL-8B at equal memory or equal KV-token count. Both use the age tiers and exposure-normalized attention. 
    Parentheses show accuracy relative to each backbone’s own full-KV baseline.
    }
    \centering
    \resizebox{\linewidth}{!}{
      \begin{tabular}{lcccc}
        \toprule
        \textbf{Backbone} & \textbf{MiB} & \textbf{KV tokens}
          & \textbf{CG (\%)} & \textbf{LV (\%)} \\
        \midrule
        Qwen3.5-9B (hybrid)
          & 146 & 3088
          & 47.1 {\scriptsize (83\%)}
          & 49.3 {\scriptsize (74\%)} \\
        Qwen3-VL-8B, equal memory
          & 146 & 1038
          & 35.8 {\scriptsize (69\%)}
          & 38.0 {\scriptsize (60\%)} \\
        Qwen3-VL-8B, equal tokens
          & 434 & 3088
          & 41.1 {\scriptsize (80\%)}
          & 45.7 {\scriptsize (72\%)} \\
        \bottomrule
      \end{tabular}}
    \label{tab:backbone_comparison}
    \vspace{-1em}
\end{table}

\subsection{Hybrid backbones retain more tokens per byte}
\label{sec:hybrid_backbone}
Under a fixed memory budget, the storage cost per token determines how much explicit context a model can retain.
Full-attention VLMs cache keys and values in every layer.
Qwen3-VL-8B~\cite{bai2025qwen3}, for example, requires 144\,KiB per token.
Hybrid backbones, such as Qwen3.5-9B~\cite{qwen3.5}, is a more economical strategy that replace most full-attention layers with linear-attention layers that maintain fixed-size states.

We use Qwen3.5-9B, which contains 24 Gated DeltaNet (GDN) layers~\cite{yang2025gated} and eight full-attention layers.
Under our inference configuration, its recurrent and convolution states occupy a fixed 49.5\,MiB, while the attention layers require 32\,KiB of KV storage per token.

\cref{tab:backbone_comparison} compares the two backbones using the same age-tiered, exposure-normalized attention rule.
At 146\,MiB memory limitation, Qwen3.5-9B retains 3,088 KV tokens, compared with 1,038 for Qwen3-VL-8B.
Their accuracies correspond to 83\% / 74\% and 69\% / 60\% of their respective full-KV baselines on CG-Bench / LVBench.
Allowing Qwen3-VL-8B the same 3,088 tokens requires 434\,MiB and raises these fractions to 80\% / 72\%.
Thus, the hybrid backbone accommodates approximately three times as many KV tokens at the same memory budget.

\begin{table}[t]
  \caption{
  \textbf{Performance under diverse KV cache strategies on Qwen3.5-9B.}
  Bounded-cache settings use 146\,MiB.
  No-video, unbounded full-KV and Recent results are references.
  Recent + History strategy adopts three different select methods.
  }
  \centering
  \resizebox{\linewidth}{!}{%
  \begin{tabular}{lccc}
    \toprule
    \textbf{KV kept} & \textbf{DelayRecall(\%)} & \textbf{CG(\%)} & \textbf{LV(\%)} \\
    \midrule
    \multicolumn{4}{l}{\emph{\textbf{Reference}}} \\
    \quad No video & 31.0 & 34.7 & 27.2 \\
    \quad Recent only ($W{=}3072$) & 28.8 & 39.2 & 39.1 \\
    \quad Full KV & 77.0 & 56.8 & 66.7 \\
    \midrule
    \multicolumn{4}{l}{\textbf{\emph{Recent + History} ($2048{+}1024$), history selected by}} \\
    \quad random & 34.3 & 45.3 & 45.1 \\
    \quad attention & 48.0 & 45.7 & 46.4 \\
    \quad $\beta\|e\|$ & 58.0 & 46.2 & 46.9 \\
    \bottomrule
  \end{tabular}}
  \label{tab:history}
\end{table}

\subsection{Does explicit history help beyond recurrent state?}
\label{sec:token_score}
In a hybrid backbone, GDN states remain fixed in size, whereas the full-attention KV cache grows with the sequence length.
A bounded-memory implementation must therefore limit the retained KV at all times.
Since the recurrent state has processed the entire stream, effectively arrange the limited KV capability is significant to improve recall and recent context understanding.

We compare two configurations on Qwen3.5-9B. 
Both retain 16 sink tokens and maintain recurrent and convolution states throughout the stream.
\textit{Recent-only} retains the most recent \(W=3072\) tokens and discards older KV.
\textit{Recent + history} retains \(W=2048\) recent tokens and reserves \(H=1024\) slots for randomly selected older tokens.
We call these older KV entries the \textit{history buffer}.
Random selection tests the value of explicit history without relying on a particular importance score.

As shown in \cref{tab:history}, allocating part of the budget to random history improves accuracy from 28.8\% to 34.3\% on DelayRecall, from 39.2\% to 45.3\% on CG-Bench, and from 39.1\% to 45.1\% on LVBench.
Applying attention and $\beta\|e\|$ strategies brings a consistent performance gain, especially on DelayRecall (48.0\% for attention and 58.0\% for $\beta\|e\|$). 
These improvements occur despite shortening the recent window by one third.
It indicates that retaining historical KV is still effective for a hybrid backbone.

\begin{table}[t]
  \caption{
  \textbf{Which cue tokens survive on DelayRecall.}
  We report the percentage of cue tokens still cached at question time for DelayRecall clips inserted at 5, 20, and 35 minutes into the stream.
  These columns indicate insertion times, and the values measure token retention.
  }
  \centering
  \resizebox{\linewidth}{!}{%
  \begin{tabular}{lccc}
    \toprule
    \textbf{History-selection score}
      & \textbf{5\,min} & \textbf{20\,min} & \textbf{35\,min} \\
    \midrule
    Accumulated attention~\cite{zhang2023h2o}
      & 13.1 & 0.9 & 0.2 \\
    Exposure-normalized attention~\cite{ren2024efficacy}
      & 11.7 & 8.8 & 6.4 \\
    Write magnitude ~\cite{cui2026hippocampus}
      & 21.1 & 12.0 & 5.9 \\
    \bottomrule
  \end{tabular}}
  \label{tab:importance_score}
  \vspace{-1em}
\end{table}

We next examine which historical tokens survive under different importance scores.
Using the same Qwen3.5-9B backbone and the 146\,MiB budget, we fix 16 sink tokens, \(W=2048\), and \(H=1024\).
At each eviction, tokens leaving the recent window compete with the existing history in a single pool without age partitioning.
We compare three prevalent select strategies: accumulated attention~\cite{zhang2023h2o}, exposure-normalized attention~\cite{ren2024efficacy}, and recurrent-state write magnitude ~\cite{cui2026hippocampus}.

On DelayRecall, all rules use identical video inputs and question schedules.
We measure the percentage of cue tokens still cached at question time, grouped by clip insertion time (\cref{tab:importance_score}).
The columns indicate insertion times, not question delays.

Accumulated attention retains 13.1\%, 0.9\%, and 0.2\% of cue tokens for clips inserted at 5, 20, and 35 minutes, respectively.
This disparity is consistent with the exposure advantage of early tokens, which have more opportunities to accumulate attention.
Exposure normalization reduces the disparity, yielding 11.7\%, 8.8\%, and 6.4\%.
Write magnitude retains substantially more before 30min: 21.1\%, 12.0\%.
These high rates are consistent with its sensitivity to the scene changes introduced by inserted clips.

The results illustrate different retention preferences:
attention accumulation favors early exposure, while write magnitude emphasizes novelty on arrival.
High cue retention in this diagnostic does not establish general superiority, particularly for relevant details within continuous video.

\section{Method}

\begin{figure*}[t]
  \centering
  \includegraphics[width=\linewidth]{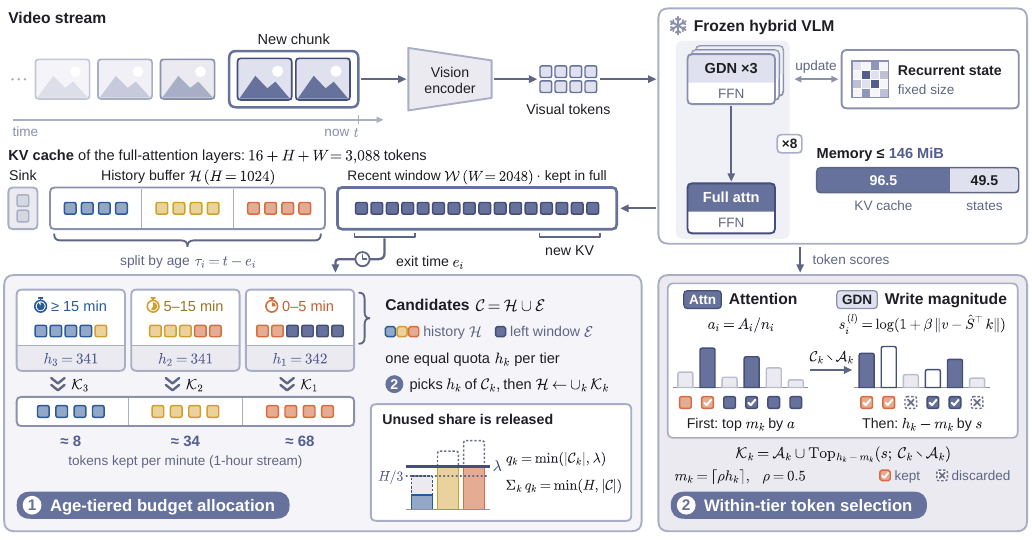}
  \caption{\textbf{\method allocates the history budget by age before selecting tokens.}
  Each new chunk updates the fixed-size recurrent state (GDN layers) and appends new KV to the recent window (full-attention layers).
  \textbf{(1)}~Tokens leaving the window join the existing history in three age tiers with equal quotas; tiers short of candidates release their unused share (inset).
  \textbf{(2)}~Each tier fills half of its quota by exposure-normalized attention and the rest by write magnitude.}
  \label{fig:method}
  \vspace{-1em}
\end{figure*}
\subsection{Retention biases of history selection}
\label{sec:biases}

Motivated by \cref{sec:preliminary}, we propose \method, a training-free and query-independent retention policy for frozen hybrid VLMs (\cref{fig:method}).
\method preserves recent KV in full and allocates a fixed history budget across age tiers before selecting tokens within each tier, which separates historical age allocation from importance-based selection.

\subsection{Streaming Execution and Memory Layout}
\label{sec:streaming_execution}
\method processes video incrementally using a frozen hybrid VLM.
As illustrated in \cref{fig:method} (top), frames are encoded into visual tokens and fed to the backbone. 
The GDN recurrent and convolution states advance continuously through the stream.
\method manages the KV cache of the full-attention layers without modifying the model weights.

We organize the retained KV into three components(\cref{fig:method}, middle):
a fixed prefix of 16 sink tokens,
a recent window \(\mathcal{W}\) containing at most \(W\) tokens,
and a history buffer \(\mathcal{H}\) containing at most \(H\) tokens that have left the recent window.
The recent window is preserved in full.
When new tokens cause it to exceed \(W\), the oldest entries leave the window and become candidates for historical retention.
Together with the existing history, these candidates compete for the \(H\) historical slots.
We first allocate these slots across age tiers (\cref{sec:age_allocation}), then select tokens within each tier
(\cref{sec:token_selection}).
Retained entries preserve their original positional encodings.

By default, we use \(W=2048\) and \(H=1024\).
Including sink tokens, the resulting 3,088 KV tokens occupy 96.5\,MiB on Qwen3.5-9B.
Together with the fixed 49.5\,MiB recurrent and convolution states, total persistent memory is bounded at 146\,MiB, excluding model weights.

Retention is performed during video ingestion, before questions are available.
Each question is answered on a temporary branch of the current states and KV cache.
After answering, the streaming states and cache are restored, so questions and answers do not affect subsequent retention.

\subsection{Age-Tiered Budget Allocation}
\label{sec:age_allocation}
\method separates the allocation of historical memory across ages from the selection of tokens within each age range(\cref{fig:method}\,(1)).
At each eviction, we first construct a candidate set
\begin{equation}
    \mathcal{C} = \mathcal{H} \cup \mathcal{E},
\end{equation}
where \(\mathcal{H}\) is the existing history and \(\mathcal{E}\) contains tokens just leaving the recent window.
For each token \(i\), we record its window-exit time \(e_i\).
Its age at the current video time \(t\) is
\begin{equation}
    \tau_i = t - e_i.
\end{equation}
Age is measured from window exit, rather than token arrival, and is not reset when a token changes tiers.
\vspace{-1em}

\paragraph{Age tiers.}
To inform the tier boundaries, we investigate the age distribution of retained historical tokens across multiple datasets~\cite{ma2026scalelong,chen2025cg}.
For questions asked after the 30-minute mark, an average of 680 of the 1,024 history tokens retained by exposure-normalized attention had left the recent window within the preceding five minutes.
This concentration motivates allocating memory explicitly across historical age ranges, so that older history retains capacity alongside the recent history favored by attention.
Guided by these investigations, we adopt three tiers based on time since window exit: \(0\)--\(5\) minutes, \(5\)--\(15\) minutes, and \(15\) minutes or more.
The five-minute boundary separates the concentrated recent history, while the additional fifteen-minute boundary distinguishes intermediate from distant history.
\begin{equation}
\begin{aligned}
    \mathcal{C}_1 &= \{i \in \mathcal{C}: 0 \leq \tau_i < 300\},\\
    \mathcal{C}_2 &= \{i \in \mathcal{C}: 300 \leq \tau_i < 900\},\\
    \mathcal{C}_3 &= \{i \in \mathcal{C}: \tau_i \geq 900\},
\end{aligned}
\end{equation}
with time measured in seconds.
These boundaries are fixed after development and remain independent of incoming questions.
\vspace{-1em}

\paragraph{Capacity-aware allocation.}
We assign equal weight to the three tiers, while accounting for their available candidates.
The continuous quota of tier \(k\) is
\begin{equation}
    q_k = \min\bigl(|\mathcal{C}_k|,\lambda\bigr),
    \qquad
    \sum_{k=1}^{3} q_k = \min(H,|\mathcal{C}|),
\end{equation}
where \(\lambda\) is chosen to satisfy the total budget.
Therefore, a tier with too few candidates will release its unused share to the remaining tiers. 

We convert these quotas to integers \(h_k\) using the largest-remainder method, breaking ties in favor of younger tiers.
When all tiers have sufficient candidates, \(H=1024\) gives quotas of \(342 / 341 / 341\).
During early streaming, when only the youngest tier is populated, it can use the entire history budget.
This avoids reserving empty slots for historical ages that have not yet appeared.
The resulting quotas determine how many tokens each tier retains; selection within each tier is described next.
\vspace{-1em}

\paragraph{Principle of the age tier settings.} 
The three tiers cover progressively longer time spans, including recent history (roughly the last 5 minutes), intermediate history, and all earlier history. 
Each tier receives the same token budget despite covering an increasingly longer period, so the number of tokens allocated per minute decreases with age. 
For example, in a one-hour stream, the three tiers retain approximately 68, 34, and 8 tokens per minute, respectively. 
In other words, recent history is preserved at higher resolution, while older history is represented more coarsely. 
However, no time period is ever compressed to zero, and the allocation remains stable regardless of the stream's total length.
\vspace{-1em}

\subsection{Within-Tier Token Selection}
\label{sec:token_selection}
Each age tier \(\mathcal{C}_k\) is assigned to a quota \(h_k\).
Inspired by \cref{sec:token_score}, due to inevitable biases introduced by single token select strategy, we apply two complementary signals: the accumulated attention of H2O~\cite{zhang2023h2o}, normalized by exposure as in RoCo~\cite{ren2024efficacy}, and recurrent-state write magnitude~\cite{cui2026hippocampus}.
The same selection rule is applied independently within every tier.
\vspace{-1em}

\paragraph{Exposure-normalized attention.}
Following RoCo~\cite{ren2024efficacy}, we normalize the accumulated attention received by token \(i\) by its exposure:
\begin{equation}
    a_i = \frac{A_i}{n_i},
\end{equation}
where \(A_i\) is its accumulated attention and \(n_i\) is the number of steps available for attention.
This normalization reduces the exposure advantage of earlier tokens.
\vspace{-1em}

\paragraph{Recurrent-state write magnitude.}
Following the design of HOLA~\cite{cui2026hippocampus}, we estimate how strongly token \(i\) writes into the state of GDN layer \(l\):
\begin{equation}
    s_i^{(l)}=\log\left(1+
    \beta_i^{(l)}
        \left\|
            v_i^{(l)}
            -
            \hat{S}_i^{(l)\top} k_i^{(l)}
        \right\|
    \right),
\end{equation}
where \(\beta_i^{(l)}\) is the write gate, \(k_i^{(l)}\) is the L2-normalized key, and \(\hat{S}_i^{(l)}\) denotes the state at the start of the chunk containing token \(i\), decayed to token \(i\).
The gated residual norm is averaged over the value heads of the layer before the logarithm.
The residual measures how much the token's value differs from the state prediction.
Using the chunk-start state approximates the token-wise recurrent computation.
We causally z-normalize the scores within each GDN layer and average the normalized scores \(\tilde{s}_i^{(l)}\) across the \(L=24\) GDN layers:
\begin{equation}
    s_i = \frac{1}{L}\sum_{l=1}^{L}\tilde{s}_i^{(l)}.
\end{equation}
Each token retains its own score, rather than a score averaged over a temporal slice.
\vspace{-1em}

\paragraph{Dual-score selection.}
Within tier \(k\)(\cref{fig:method}\,(2)), we first select \(m_k=\lceil\rho h_k\rceil\) tokens by attention, then fill the remaining slots by write magnitude:
\begin{equation}
\begin{aligned}
    \mathcal{A}_k
    &=
    \operatorname{Top}_{m_k}(a;\mathcal{C}_k),\\
    \mathcal{K}_k
    &=
    \mathcal{A}_k
    \cup
    \operatorname{Top}_{h_k-m_k}
    (s;\mathcal{C}_k\setminus\mathcal{A}_k).
\end{aligned}
\end{equation}
Here, \(\operatorname{Top}_{m}(f;\mathcal{X})\) returns the \(m\) candidates in \(\mathcal{X}\) with the highest scores under \(f\).
Excluding \(\mathcal{A}_k\) from the second selection prevents duplicate entries.
We fix \(\rho=0.5\) for all tiers.
The selected sets are merged into the updated history buffer, \(\mathcal{H}\leftarrow\bigcup_k\mathcal{K}_k\), and stored in their original temporal order.
All unselected candidates are discarded.

\begin{table*}[t]
  \centering
  \small
  \setlength{\tabcolsep}{5.5pt}
  \caption{\textbf{Retention rules on the same backbone at the same memory (146\,MiB).}
  Each cell reports accuracy (\%) on Qwen3.5-9B\,/\,Qwen3.5-4B.
  Bold marks the best compressed rule for each backbone, including ties.
  Full KV keeps every token, and No video sees only the question.}
  \label{tab:samebackbone}
  \begin{tabular}{lccccccc}
    \toprule
    Method & DelayRecall & CG-Bench & LVBench & OVO-Bench & Video-MME & MLVU & Video-MME-v2 \\
    \midrule
    Full KV & 77.0\,/\,69.0 & 56.8\,/\,50.8 & 66.7\,/\,58.4 & 62.5\,/\,58.4 & 72.0\,/\,67.6 & 77.9\,/\,69.7 & 30.0\,/\,25.1 \\
    No video & 31.0\,/\,19.2 & 34.7\,/\,27.6 & 27.2\,/\,27.9 & 40.1\,/\,42.4 & 43.6\,/\,40.2 & 44.9\,/\,41.5 & 18.2\,/\,16.4 \\
    \midrule
    InfiniPot-V~\cite{kim2026infinipot} & 58.8\,/\,57.5 & 46.5\,/\,46.0 & 47.1\,/\,44.8 & 53.8\,/\,48.9 & 65.5\,/\,61.9 & 69.1\,/\,64.2 & 24.3\,/\,\textbf{22.1} \\
    CoRDS~\cite{mahdizadeh2026cords} & 55.0\,/\,52.5 & 44.1\,/\,40.8 & 47.4\,/\,41.9 & 53.8\,/\,52.7 & 64.0\,/\,60.5 & 69.7\,/\,63.9 & 21.7\,/\,20.9 \\
    HERMES~\cite{zhang2026hermes} & 40.0\,/\,40.8 & 41.9\,/\,40.5 & 43.6\,/\,39.7 & 54.0\,/\,50.4 & 65.9\,/\,60.7 & \textbf{70.3}\,/\,63.7 & 24.7\,/\,21.2 \\
    DeltaS~\cite{kwon2026deltas} & 63.5\,/\,61.0 & 44.4\,/\,43.1 & 47.7\,/\,42.5 & 56.7\,/\,\textbf{53.2} & 65.4\,/\,62.0 & 69.2\,/\,63.3 & 24.0\,/\,21.0 \\
    KeyDiff~\cite{park2026keydiff} & 58.5\,/\,53.3 & 41.7\,/\,41.7 & 42.3\,/\,39.1 & 50.0\,/\,47.9 & 64.2\,/\,60.6 & 68.1\,/\,62.9 & 23.3\,/\,21.0 \\
    STC~\cite{wang2026accelerating} & 43.0\,/\,41.0 & 43.1\,/\,42.3 & 43.2\,/\,40.6 & 52.7\,/\,51.7 & 63.2\,/\,59.5 & 64.5\,/\,59.6 & 20.3\,/\,20.7 \\
    \midrule
    \method (ours) & \textbf{65.5}\,/\,\textbf{61.3} & \textbf{49.5}\,/\,\textbf{47.2} & \textbf{52.2}\,/\,\textbf{48.5} & \textbf{57.2}\,/\,\textbf{53.2} & \textbf{67.1}\,/\,\textbf{63.8} & 69.9\,/\,\textbf{64.4} & \textbf{24.8}\,/\,\textbf{22.1} \\
    \bottomrule
  \end{tabular}
\end{table*}

\section{Experiments}
\label{sec:exp}

\subsection{Experimental Setup}
\label{sec:setup}

\paragraph{Benchmarks.}
We evaluate under two protocols.
In the \emph{streaming} protocol, each question is asked while the stream is running, after its evidence has passed.
It covers four benchmarks: our DelayRecall, a diagnostic that inserts real clips with human-annotated questions into hour-long streams~\cite{zhang2025flash,grauman2022ego4d} and asks each question after a prescribed delay; the long-video benchmarks CG-Bench~\cite{chen2025cg} and LVBench~\cite{wang2025lvbench}, whose questions we ask 5--30\,min after their evidence; and the backward-tracing tasks of the online benchmark OVO-Bench~\cite{niu2025ovo}.
In the \emph{offline} protocol, each question is asked once after the whole video, on Video-MME~\cite{fu2025video}, MLVU~\cite{zhou2025mlvu}, and Video-MME-v2~\cite{fu2026video}.
A held-out set from CG-Bench and ScaleLong~\cite{ma2026scalelong} tests generalization to videos unseen during development.
Details are provided in the supplementary material.
\begin{figure}[t]
  \centering
  \includegraphics[width=\linewidth]{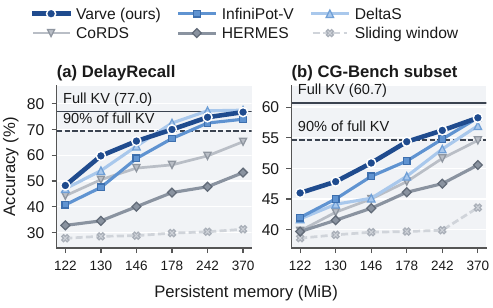}
  \caption{\textbf{Accuracy under different memory budgets on Qwen3.5-9B.}
  \method is the most accurate rule at every budget on the CG-Bench subset (tied at 370\,MiB) and at the three smallest on DelayRecall, where DeltaS is up to 2.5\,pp higher beyond.
  Solid and dashed lines mark full KV and 90\% of it.}
  \label{fig:memorycurve}
  \vspace{-1em}
\end{figure}
We describe the setup in \cref{sec:setup}, report the main results as six findings in \cref{sec:main_result}, and identify the source of the gains with ablations in \cref{sec:ablation}.

\paragraph{Models and baselines.}
We use frozen Qwen3.5-9B as the main model and Qwen3.5-4B to test transfer, without any training.
We compare \method with six retention rules: InfiniPot-V~\cite{kim2026infinipot}, CoRDS~\cite{mahdizadeh2026cords}, HERMES~\cite{zhang2026hermes}, KeyDiff~\cite{park2026keydiff}, STC~\cite{wang2026accelerating} and one contemporaneous DeltaS~\cite{kwon2026deltas}.
For a fair comparison, all rules run in the same executor on the same backbone and under the same persistent memory of 146\,MiB (\cref{sec:streaming_execution}), with identical sink tokens, recent window, history size, and eviction schedule, and none of them sees the question.
Each rule follows its official or reference implementation where available; HERMES and DeltaS are re-implemented from their papers, as the HERMES code does not support this backbone and the DeltaS public code is empty.
Full KV (no eviction) and No video (question only) serve as upper and lower references.
Deviations from the original methods, and results of the original methods on their own backbones with official code and weights, are reported in the supplementary material.
\vspace{-1em}

\paragraph{Implementation details.}
Videos are fed at 1\,FPS (2\,FPS on OVO-Bench) in chunks of eight frames, and eviction runs after every chunk.
Each question is answered with greedy decoding on a read-only branch, after which the cache and states are restored, so earlier questions never enter the video memory.
\method uses the default settings of \cref{sec:streaming_execution,sec:token_selection} on all benchmarks and both backbones.
We report accuracy and run all experiments on NVIDIA H100 GPUs.
Further details as paired bootstrap intervals are in the supplementary material.

\subsection{Main Results}
\label{sec:main_result}

\paragraph{\method achieves the best delayed recall at a fixed budget.}
\Cref{tab:samebackbone} compares seven retention rules on the same backbone at the same 146\,MiB.
On Qwen3.5-9B, \method ranks first on all four streaming benchmarks, and its lead is largest on the long natural videos of CG-Bench and LVBench, where every other rule is at least 3.0 and 4.5\,pp lower.
DeltaS comes closest on DelayRecall and OVO-Bench, 2.0 and 0.5\,pp lower, but falls 5.1 and 4.5\,pp behind on CG-Bench and LVBench.
KeyDiff and STC, designed for language-model caches and for pruning tokens before the language model, trail \method by at least 6.4\,pp on these two benchmarks.
All rules share the backbone and the memory, so these gaps come from which tokens are kept: the age tiers keep both the near and the distant past, and the two scores select abrupt changes as well as tokens that later frames keep attending to (\cref{sec:ablation}).
\vspace{-1em}

\paragraph{This gain does not cost offline understanding.}
On the three offline benchmarks, \method reaches 67.1\% on Video-MME, 1.2\,pp above the next best rule.
On MLVU and Video-MME-v2, where the top three rules lie within 1\,pp of each other, it is 0.4\,pp below and 0.1\,pp above HERMES.
Relative to full KV, it retains 83--93\% of the accuracy on the three benchmarks.
Whole-video questions may concern any period of the video, and the age tiers that keep the distant past for delayed recall also keep every period represented in the history.
The same memory therefore serves streaming and offline questions alike.
\vspace{-1em}

\paragraph{The results transfer to a smaller backbone.}
\label{sec:4b}
On Qwen3.5-4B with the same budget and hyperparameters, \method is the best or tied-best rule on all seven benchmarks.
It leads CG-Bench and LVBench by 1.2 and 3.7\,pp, ties with DeltaS on OVO-Bench and with InfiniPot-V on Video-MME-v2, and stays 0.3\,pp ahead of DeltaS on DelayRecall.
From Qwen3.5-9B to Qwen3.5-4B, full KV loses 4.1--8.3\,pp while \method loses 2.3--5.5\,pp, so the share of full-KV accuracy it retains rises from 78--93\% to 83--94\%.
\method therefore remains effective on a weaker model of the same hybird attention without retuning, and its gap to full KV does not widen.
\vspace{-1em}

\begin{figure}[t]
  \centering
  \includegraphics[width=\linewidth]{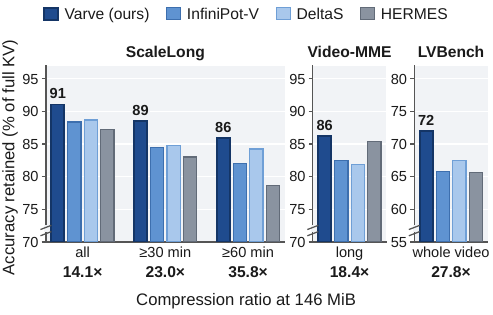}
  \caption{\textbf{Accuracy retained at a fixed 146\,MiB as the compression ratio grows.} Bars show accuracy relative to full KV on Qwen3.5-9B, with the compression ratio in bold under each group; \method retains the largest share in all five.ScaleLong questions are grouped by the stream time at which they are asked; on Video-MME and LVBench each question follows the whole video.}
  \label{fig:compression}
\end{figure}

\begin{table}[t]
  \centering
  \small
  \setlength{\tabcolsep}{4pt}
  \caption{\textbf{Memory needed to reach 90\% of full-KV accuracy on Qwen3.5-9B.}
  We report total persistent memory (KV plus 49.5\,MiB of state) and the corresponding compression ratio.
  $W$ is the memory of a rule divided by that of the most frugal listed rule, taking the larger value over the two evaluation sets.
  $>$370: not reached within the scanned budgets.}
  \label{tab:memory}
  \begin{tabular}{lccccc}
    \toprule
    & \multicolumn{2}{c}{DelayRecall} & \multicolumn{2}{c}{CG-Bench subset} & \\
    \cmidrule(lr){2-3}\cmidrule(lr){4-5}
    Method & MiB\,$\downarrow$ & Ratio\,$\uparrow$ & MiB\,$\downarrow$ & Ratio\,$\uparrow$ & $W\,\downarrow$ \\
    \midrule
    Sliding window & $>$370 & $<$8.5$\times$ & $>$370 & $<$4.1$\times$ & -- \\
    CoRDS & $>$370 & $<$8.5$\times$ & $>$370 & $<$4.1$\times$ & -- \\
    HERMES & $>$370 & $<$8.5$\times$ & $>$370 & $<$4.1$\times$ & -- \\
    InfiniPot-V & 205 & 15.4$\times$ & 238 & 6.3$\times$ & 1.29 \\
    DeltaS & \textbf{166} & \textbf{19.0}$\times$ & 283 & 5.3$\times$ & 1.53 \\
    \midrule
    \method (ours) & 172 & 18.3$\times$ & \textbf{185} & \textbf{8.2}$\times$ & \textbf{1.04} \\
    \bottomrule
  \end{tabular}
\end{table}

\paragraph{The advantage holds across memory budgets.}
\label{sec:memory}
Varying the history from 256 to 8,192 tokens changes the total memory from 122 to 370\,MiB (\cref{fig:memorycurve}).
On the CG-Bench subset, \method is the most accurate rule at every budget, tied with InfiniPot-V only at 370\,MiB.
On DelayRecall, it leads at the three smallest budgets, and DeltaS is at most 2.5\,pp higher beyond.
Reaching 90\% of full-KV accuracy takes \method 185\,MiB on the CG-Bench subset and 172\,MiB on DelayRecall, i.e., 8.2$\times$ and 18.3$\times$ compression (\cref{tab:memory}).
DeltaS is thus frugal on abrupt clips but needs 53\% more memory than \method on continuous video, whereas \method stays within 4\% of the most frugal rule on both ($W{=}1.04$).
By combining the two scores with the age tiers, \method keeps near and distant segments marked by either signal as the stream runs, and compresses the out-of-window history so that 172 and 185\,MiB suffice to retain 90\% of full-KV accuracy on DelayRecall and the CG-Bench subset (\cref{sec:ablation}).

\vspace{-1em}
\paragraph{Accuracy degrades gracefully as the stream grows.}
At a fixed 146\,MiB, the compression ratio rises with stream length (\cref{fig:compression}).
On the held-out ScaleLong videos, it is 14.1$\times$ over all questions, 23.0$\times$ for questions asked at least 30\,min into the stream, and 35.8$\times$ after 60\,min.
\method retains 91\%, 89\%, and 86\% of full-KV accuracy in the three cases, the largest share each time, whereas HERMES falls from 87\% to 79\%.
When the question follows a whole video, \method again retains the largest share: 86\% on the long videos of Video-MME (18.4$\times$) and 72\% on LVBench (27.8$\times$), where every rule loses more than 17\,pp to full KV.
Each age tier keeps an equal share of the budget, so a longer stream thins the oldest tier instead of dropping it, and the distant past stays in memory however long the stream runs.

\begin{figure}[t]
  \centering
  \includegraphics[width=\linewidth]{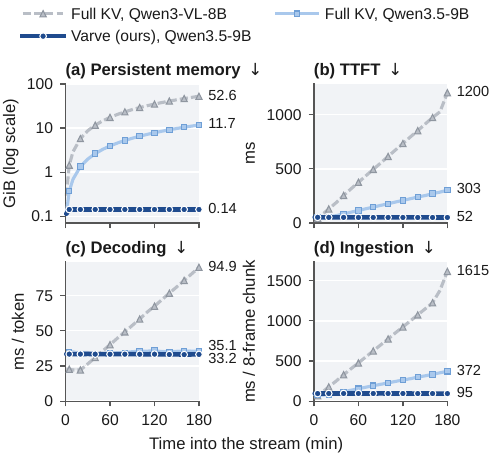}
  \caption{\textbf{Memory and latency over a three-hour stream.}\method stays constant in all four metrics, while full KV grows in memory, time to first token (TTFT), and ingestion time on both backbones, and in decoding time on Qwen3-VL-8B. Lines are medians over the four longest ScaleLong test videos, with the value at 180\,min on the right; (a) uses a log scale.}
  \label{fig:efficiency}
  \vspace{-1em}
\end{figure}

\vspace{-1em}
\paragraph{Memory and latency stay constant over hours.}
\label{sec:overhead}
We measure the cost of \method on the ScaleLong videos (192--234\,min; \cref{fig:efficiency}).
Once the budget is full, \method holds 146\,MiB, and its time to first token (TTFT, 52--53\,ms), decoding time (33\,ms per token), and ingestion time (95--97\,ms per 8-frame chunk) stay flat up to 180\,min.
Full KV on the same backbone grows to 11.7\,GiB (82$\times$), 303\,ms TTFT (5.8$\times$), and 372\,ms per chunk (3.9$\times$), with a similar decoding time (35\,ms); on the full-attention Qwen3-VL-8B it reaches 52.6\,GiB and 1.2\,s TTFT.
Before about 30\,min, full KV ingests a chunk faster (74 versus 95\,ms at 1\,min).
The recent window and the age tiers have fixed sizes, so the KV cache is bounded and the cost of attention no longer depends on stream length; the price is a fixed overhead per chunk, which pays off on streams longer than about 30\,min.

\subsection{Ablation Study}
\label{sec:ablation}
\label{sec:grouping}

\begin{table}[t]
  \centering
  \small
  \setlength{\tabcolsep}{4pt}
  \caption{\textbf{Ablations at the same 146\,MiB budget on Qwen3.5-9B.}
  The first four settings each remove one component of \method; the next two keep one score in a single pool, without tiers.
  Without history KV, the same memory holds only a sliding window of 3,072 tokens.
  Without one of the two scores, each tier is filled by the other score alone.
  Without age tiers, the two scores rank all candidates in a single pool.
  Held-out: six-cell macro accuracy, where full KV and No video reach 61.10 and 39.56.}
  \label{tab:ablation}
  \begin{tabular}{lcccc}
    \toprule
    Setting & DelayRecall & CG & LV & Held-out \\
    \midrule
    w/o history KV & 28.8 & 39.2 & 39.1 & 47.70 \\
    w/o write magnitude & 51.5 & 47.1 & 49.3 & 52.74 \\
    w/o attention & 64.5 & 48.7 & 50.0 & 52.97 \\
    w/o age tiers & 60.5 & 48.6 & 50.2 & 52.68 \\
    \midrule
    attention only & 48.0 & 45.7 & 46.4 & 51.40 \\
    write magnitude only & 58.0 & 46.2 & 46.9 & 52.25 \\
    \midrule
    \method (full) & \textbf{65.5} & \textbf{49.5} & \textbf{52.2} & \textbf{54.28} \\
    \bottomrule
  \end{tabular}
  \vspace{-1em}
\end{table}

We remove one component of \method at a time under the same 146\,MiB budget, and also keep a single score in a single pool (\cref{tab:ablation}).
Without history KV, the same memory holds only a sliding window, and accuracy falls by 10.3--36.7\,pp on the three benchmarks.
The recurrent state has processed the whole stream in both settings, so tokens beyond the recent window must be kept.
Removing write magnitude costs most on the inserted clips of DelayRecall (14.0\,pp), and removing attention costs most on the continuous video of LVBench (2.2\,pp).
Neither score alone covers both kinds of evidence, so each tier is filled by both.
Removing the tiers costs 0.9--5.0\,pp on the benchmarks, and adding them to a single score gains 1.4--6.5\,pp.
The tiers guarantee every age range a share of the budget, so the distant past stays in memory whichever score fills them.

\section{Related Work}
\label{sec:related}

\paragraph{KV-cache compression.}
General VLMs~\cite{bai2025qwen25vltechnicalreport,chen2024internvl,zhang2024llava,bai2025qwen3} use full-attention backbones whose KV cache grows with video length.
Compression methods keep attention sinks and a recent window~\cite{xiao2024efficient}; rank tokens by attention~\cite{zhang2023h2o,ren2024efficacy,kim2024infinipot}, key similarity~\cite{park2026keydiff}, or context reconstruction~\cite{kim2026kvzip}; split the budget across layers~\cite{qin2025cake}; store entries as residuals~\cite{hao2026deltakv}; merge or summarize video tokens~\cite{tao2025dycoke,shu2025video}; or treat age explicitly, through decay~\cite{matam2026memdecay} or temporal tiers that move older entries to slower, lower-precision memory~\cite{dzikanyanga2026ttkv}.
These methods target language models or offline inputs rather than unbounded video streams, where entries must be evicted before the question is known.

\vspace{-1em}
\paragraph{Streaming video understanding.}
Streaming methods mostly extend full-attention VLMs: they train dedicated memory or response modules~\cite{zeng2026streamforest,zhang2025flash,chen2026streamttt,huang2025online,qian2025dispider,wang2026streambridge,chatterjee2025streaming}, keep only a recent window~\cite{xu2026streamingvlm,shen2026simple}, drop redundant visual tokens before the language model~\cite{yao2025timechat,chen2026streamingtom,wang2026accelerating}, retrieve history at question time, from stored KV~\cite{di2025streaming,ning2026livevlm,chen2026streamkv,agarwal2026going} or external memory~\cite{gong2026grove,zhang2026weavetime}, or compress online.
Online compression acts on visual tokens, in short- to long-term tiers~\cite{xiong2025streaming,xie2026fluxmem,wu2026semantic} or by age-aware forgetting~\cite{liu2026efficient}, or on the KV cache directly, scoring entries by temporal redundancy and value norm~\cite{kim2026infinipot}, attention from template tokens~\cite{yang2025streammem}, layer-specific importance~\cite{zhang2026hermes}, or coreset selection~\cite{mahdizadeh2026cords}.
\method shares the intuition that recent history deserves finer resolution, but applies it to KV entries and gives each age range a fixed share of the budget, on a hybrid backbone that holds about three times as many tokens as Qwen3-VL-8B at our 146\,MiB budget (\cref{sec:hybrid_backbone}).
DelayRecall follows needle-style evaluation~\cite{lu2025needle}, but inserts real annotated clips and delays each question.

\vspace{-1em}
\paragraph{Hybrid models.}
Hybrid models interleave layers that carry a fixed-size recurrent state~\cite{yang2025gated} with softmax-attention layers~\cite{gu2026jet}; the latter use full attention in Qwen3.5~\cite{qwen3.5}, where they are one layer in four, and sliding windows in Samba~\cite{ren2025samba} and InfiniteVL~\cite{tao2025infinitevl}.
Since a fixed-size state is lossy for exact recall, HOLA~\cite{cui2026hippocampus} adds a bounded KV cache filled by write magnitude; we adopt this signal and show that explicit history also helps a frozen hybrid VLM (\cref{sec:token_score}).
StreamTTT~\cite{chen2026streamttt} instead trains fast weights to hold long-range history beside a short KV window.
Concurrent work DeltaS~\cite{kwon2026deltas} ranks chunks by recurrent-state drift within equal spans of the elapsed stream, whereas \method scores tokens individually and budgets history by age.

\section{Conclusion}
We presented \method, a training-free, query-independent KV-retention
policy that keeps streaming video understanding with hybrid VLMs within a fixed
memory budget.
At a fixed 146\,MiB on Qwen3.5-9B,
\method ranks first on all four streaming benchmarks, outperforming the
strongest baseline by 3.0 and 4.5\,pp on CG-Bench and LVBench, and remains
competitive on offline benchmarks. The same settings transfer to Qwen3.5-4B
without retuning and are best or tied-best on all seven benchmarks. By design,
\method keeps the model's memory and latency constant over three-hour
streams. 
Its allocation over time nevertheless follows a fixed rule with only simple
adaptation to the stream; more sophisticated allocation schemes and other
hybrid architectures remain to be explored.

{\small
\bibliographystyle{ieeenat_fullname}
\bibliography{main}}

\end{document}